\documentclass[preprint,12pt,authoryear]{elsarticle}

\usepackage[T1]{fontenc}
\usepackage{lmodern}
\usepackage{amssymb}
\usepackage{amsmath}
\usepackage{amsthm}
\usepackage[section]{placeins}
\usepackage{booktabs}
\usepackage{array}
\usepackage{tikz}
\usepackage{algorithm}
\usepackage{algpseudocode}
\usepackage{graphicx}
\usepackage[hidelinks]{hyperref}
\usetikzlibrary{arrows.meta,positioning}
\graphicspath{{figures/}}
\newcolumntype{P}[1]{>{\raggedright\arraybackslash}p{#1}}

\journal{Computers \& Operations Research}

\begin{document}

\begin{frontmatter}

\title{Learning to Warm-Start the Network Pricing Problem}

\author{Nazim Abdeerhmane Aouni\\[1mm]{\normalfont\normalsize \'Ecole nationale Sup\'erieure d'Informatique (ESI), Algiers, Algeria}\\[1mm]{\normalfont\normalsize\texttt{mn\_aouni@esi.dz}}}

\begin{abstract}
The Network Pricing Problem (NPP) is a bilevel problem in which a leader sets tolls on some arcs of a network and users respond by taking shortest paths. Exact mixed-integer linear programming (MILP) formulations become slow on large networks, and local search depends strongly on where it starts. Because operators often solve similar NPP instances repeatedly, we propose to learn good starting points from previously solved instances. An ensemble of graph neural networks, trained on solutions produced by heuristics, predicts toll vectors for a new instance. A breakpoint coordinate search then refines these predictions, evaluating each candidate with the exact response of the users. On 200 public benchmark instances, under a 60-second budget that includes inference, the learned starting points reach 93.5\% of the best-known revenue, 1.5 percentage points above the best method without learning. This gain grows to 3.2 and 3.6 points on two classes of larger networks unseen during training, one of which has a topology absent from the training data, and all three gains are statistically significant. We also find that cheap heuristic labels train better starting points than time-limited MILP labels, and that high-revenue toll vectors are usually concentrated in a single region, so a point regressor is sufficient.
\end{abstract}


\end{frontmatter}


\section{Introduction}\label{sec:intro}

Many transport and communication networks charge their users for access to some of their links. For example, road operators collect tolls on highway sections \citep{labbe1998}. Freight carriers set tariffs that shippers compare with the tariffs of competing carriers \citep{brotcorne2000}. Air navigation service providers charge airlines for flying through their airspace \citep{castelli2013}, and similar pricing decisions arise in telecommunication networks \citep{roch2005}. In each of these settings, the operator sets the prices but does not choose the routes. Instead, users take the cheapest route given the prices. A price that is too high on one link therefore pushes users toward other links and lowers the revenue that the operator collects.

The Network Pricing Problem (NPP) models this interaction. A leader sets tolls on a subset of the arcs of a network. Each user group, called a follower or a commodity, then travels from its origin to its destination on a shortest path, where path costs include the tolls. The leader maximizes the total toll revenue while anticipating these shortest-path responses. The NPP is therefore a bilevel optimization problem, and it is hard to solve. \citet{labbe1998} show that the general problem is NP-hard, \citet{roch2005} show that it is strongly NP-hard, and \citet{joret2011} shows that it is also hard to approximate.

To solve the NPP, two families of methods are used in practice. Exact methods rewrite the bilevel problem as a single-level mixed-integer linear program (MILP) and solve it with a branch-and-bound solver \citep{bui2022catalog}. They certify optimal solutions, but their running time can grow quickly with the size of the network, and under a short time limit they can return poor solutions or none at all. In contrast, heuristics and metaheuristics, such as tabu search \citep{brotcorne2012tabu}, return good solutions faster but provide no optimality guarantee. Moreover, the result of a local search depends on its starting toll vector, because the search improves the solution it starts from step by step.

This dependence on the starting point can be turned into an advantage. In many applications, the operator solves the NPP repeatedly on the same or on similar networks, for example when demand changes. Previously solved instances then contain information about where good tolls lie. Machine learning has been used in operations research to exploit such information, either inside exact solvers \citep{gasse2019} or to predict partial solutions that a solver then completes \citep{nair2020}. In this paper, we follow the second direction. A graph neural network (GNN) predicts toll vectors for a new instance, and a breakpoint coordinate search refines these predictions into high-revenue toll vectors.

This paper makes three contributions.

\begin{enumerate}
    \item We propose a GNN ensemble regressor that predicts toll vectors for the NPP. The regressor is trained on solutions produced by heuristics, and its predictions serve as starting points (seeds) for a breakpoint coordinate search.
    \item We compare the learned seeds with a cold-start MILP solver, tabu search, multistart search, random seeds, and nearest-neighbor seeds under equal wall-clock budgets. Under a 60-second budget, the learned seeds outperform the strongest classical baselines overall, with the clearest gains on larger instances and on a network topology unseen during training.
    \item We analyze how the source of the training labels, the type of learner, and the size of the training set affect the quality of the final solutions.
\end{enumerate}

The paper is organized as follows. Section~\ref{sec:problem} presents the problem formulation. Section~\ref{sec:related} reviews the literature. Section~\ref{sec:method} presents our approach. Section~\ref{sec:protocol} describes the experimental protocol, and Section~\ref{sec:results} reports the results. Section~\ref{sec:discussion} discusses the limitations of the study, and Section~\ref{sec:conclusion} concludes.

\section{Problem formulation and classical methods}\label{sec:problem}

This section defines the NPP as a bilevel problem, presents the single-level MILP used by the exact baseline, and describes the breakpoint coordinate search used by all seed-based methods. Table~\ref{tab:notation} lists the notation.

\begin{table}[!htbp]
\centering
\small
\caption{Notation used in the NPP formulation.}
\label{tab:notation}
\begin{tabular}{P{2.3cm}P{2cm}P{7.5cm}}
\toprule
Symbol & Type & Meaning \\
\midrule
$\mathcal{G}=(\mathcal{V},A)$ & graph & Directed network with nodes $\mathcal{V}$ and arcs $A$ \\
$A^1$, $A^0$ & sets & Tolled arcs and toll-free arcs, with $A^0=A\setminus A^1$ \\
$\delta^+(i)$, $\delta^-(i)$ & sets & Arcs leaving node $i$ and arcs entering node $i$ \\
$K$ & set & Commodities \\
$o_k$, $d_k$ & nodes & Origin and destination of commodity $k$ \\
$\eta_k$ & parameter & Demand of commodity $k$ \\
$c_a$ & parameter & Nonnegative fixed cost of arc $a$ \\
$\mathcal{P}_k$ & set & Directed paths from $o_k$ to $d_k$ \\
$\mathcal{S}_k(\mathbf{T})$ & set & Shortest paths of commodity $k$ under tolls $\mathbf{T}$ \\
$T_j$ & variable & Toll on tolled arc $j$ \\
$x_{ka}$ & variable & Equals 1 if commodity $k$ uses tolled arc $a$ \\
$y_{ka}$ & variable & Flow of commodity $k$ on toll-free arc $a$ \\
$f_{ka}$ & variable & Flow of commodity $k$ on arc $a$, equal to $x_{ka}$ or $y_{ka}$ \\
$p_{kj}$ & variable & Toll paid on arc $j$ per unit of demand of commodity $k$ \\
$\lambda_{ki}$ & variable & Shortest-path dual potential of commodity $k$ at node $i$ \\
$\ell_k^{\mathrm{free}}$, $\ell_{kj}^{0}$ & parameters & Shortest-path costs used to bound useful tolls \\
$G_{kj}$, $U_j$ & parameters & Bounds on the toll that commodity $k$ can pay on arc $j$ and on any useful toll on arc $j$ \\
\bottomrule
\end{tabular}
\end{table}

\subsection{Bilevel model}

Let $\mathcal{G}=(\mathcal{V},A)$ be a directed network. The arc set $A$ is partitioned into the set $A^1$ of tolled arcs and the set $A^0=A\setminus A^1$ of toll-free arcs. Each arc $a\in A$ has a nonnegative fixed cost $c_a$, such as a travel time or a distance. A set $K$ of commodities uses the network. Commodity $k\in K$ sends a demand $\eta_k>0$ from its origin $o_k$ to its destination $d_k$. The leader chooses a nonnegative toll $T_j$ for each tolled arc $j\in A^1$, and we write $\mathbf{T}$ for the toll vector.

For a path $P$, the cost perceived by a commodity is the sum of the fixed costs of its arcs plus the tolls on its tolled arcs,
\begin{equation}
C_P(\mathbf{T})=\sum_{a\in P}c_a+\sum_{j\in P\cap A^1}T_j .
\label{eq:path-cost}
\end{equation}
Let $\mathcal{P}_k$ be the set of directed paths from $o_k$ to $d_k$. Given $\mathbf{T}$, commodity $k$ selects a path in
\begin{equation}
\mathcal{S}_k(\mathbf{T})=\arg\min_{P\in\mathcal{P}_k} C_P(\mathbf{T}),
\label{eq:shortest-path-set}
\end{equation}
which is the set of its shortest paths. As is standard for the NPP, we assume that every commodity has at least one path made only of toll-free arcs. This assumption keeps the revenue bounded, because a commodity leaves the tolled arcs as soon as their tolls make every tolled path more expensive than its best toll-free path.

The leader receives, from each commodity, the tolls on the tolled arcs of the selected path, multiplied by the demand of the commodity. The NPP is
\begin{align}
\max_{\mathbf{T},\,(P_k)_{k\in K}}
&\quad \sum_{k\in K}\eta_k\sum_{j\in P_k\cap A^1}T_j
\label{eq:bilevel}\\
\text{s.t.}
&\quad P_k\in\mathcal{S}_k(\mathbf{T}), && k\in K, \nonumber\\
&\quad T_j\geq 0, && j\in A^1. \nonumber
\end{align}
The leader maximizes over the tolls and over the shortest paths of the followers jointly. This implements the optimistic convention. When a commodity has several shortest paths, it selects the one that gives the leader the largest revenue.

\subsection{Single-level MILP}

The exact baseline solves a single-level MILP from the family of formulations based on the optimality conditions of the follower problem, one of the families catalogued by \citet{bui2022catalog}. This family goes back to the strong-duality formulation of \citet{brotcorne2001}. The idea is to replace each shortest-path problem by three groups of constraints. Primal constraints describe a path from $o_k$ to $d_k$. Dual constraints describe node potentials that never exceed the cost of any path. A strong-duality constraint forces the cost of the selected path to equal the potential of the destination. Together, these constraints hold exactly when the selected path is a shortest path.

For each commodity $k$, the binary variable $x_{ka}$ indicates whether commodity $k$ uses tolled arc $a$, and the continuous variable $y_{ka}\in[0,1]$ gives its flow on toll-free arc $a$. We write $f_{ka}$ for either variable, so that $f_{ka}=x_{ka}$ on tolled arcs and $f_{ka}=y_{ka}$ on toll-free arcs. The variable $\lambda_{ki}$ is the dual potential of commodity $k$ at node $i$. The toll that commodity $k$ pays on arc $j$ equals the product $T_jx_{kj}$. Because this product is not linear, the model introduces a variable $p_{kj}\geq0$ that takes its value.

The leader's objective is
\begin{equation}
\max \sum_{k\in K}\eta_k\sum_{j\in A^1}p_{kj}.
\label{eq:milp-objective}
\end{equation}
For each commodity, the follower constraints are
\begin{align}
\sum_{a\in\delta^+(i)} f_{ka}-\sum_{a\in\delta^-(i)} f_{ka}
&=
\begin{cases}
1 & i=o_k,\\
-1 & i=d_k,\\
0 & \text{otherwise},
\end{cases}
&& i\in\mathcal{V},\ k\in K,
\label{eq:flow}\\
\lambda_{kv}-\lambda_{ku}
&\leq c_a+T_a,
&& a=(u,v)\in A^1,\ k\in K,
\label{eq:dual-toll}\\
\lambda_{kv}-\lambda_{ku}
&\leq c_a,
&& a=(u,v)\in A^0,\ k\in K,
\label{eq:dual-free}\\
\lambda_{k o_k}&=0,
&& k\in K,
\label{eq:origin-potential}\\
\sum_{a\in A}c_a f_{ka}+\sum_{j\in A^1}p_{kj}
&=\lambda_{k d_k},
&& k\in K.
\label{eq:strong-duality}
\end{align}
Constraints~\eqref{eq:flow} send one unit of flow from $o_k$ to $d_k$. Constraints~\eqref{eq:dual-toll}--\eqref{eq:origin-potential} make $\lambda_{ki}$ a lower bound on the cost of reaching node $i$ from $o_k$ under the current tolls. Constraint~\eqref{eq:strong-duality} states that the cost of the selected path, tolls included, reaches this lower bound at the destination. The selected path is therefore a shortest path.

The product $p_{kj}=T_jx_{kj}$ is linearized with bounds on the tolls,
\begin{align}
0\leq T_j&\leq U_j, && j\in A^1, \label{eq:toll-bound}\\
0\leq p_{kj}&\leq G_{kj}x_{kj}, && k\in K,\ j\in A^1, \label{eq:p-upper-x}\\
p_{kj}&\leq T_j, && k\in K,\ j\in A^1, \label{eq:p-upper-T}\\
p_{kj}&\geq T_j-U_j(1-x_{kj}), && k\in K,\ j\in A^1.
\label{eq:big-m}
\end{align}
When $x_{kj}=0$, constraint~\eqref{eq:p-upper-x} gives $p_{kj}=0$. When $x_{kj}=1$, constraints~\eqref{eq:p-upper-T} and \eqref{eq:big-m} give $p_{kj}=T_j$. The variable domains are $x_{ka}\in\{0,1\}$ for $a\in A^1$, $0\leq y_{ka}\leq1$ for $a\in A^0$, $p_{kj}\geq0$, and $\lambda_{ki}$ free.

The bounds come from shortest-path computations with zero tolls. Let $\ell_k^{\mathrm{free}}$ be the cost of the shortest path of commodity $k$ that uses only toll-free arcs. Let $\ell_{kj}^{0}$ be the cost of the shortest path of commodity $k$ that uses arc $j$ when all tolls are zero. We set $G_{kj}=\max\{0,\ell_k^{\mathrm{free}}-\ell_{kj}^{0}\}$ and $U_j=\max_{k\in K}G_{kj}$. Commodity $k$ uses arc $j$ only if the cost of a path through $j$ does not exceed $\ell_k^{\mathrm{free}}$. Because the other tolls are nonnegative, this requires $\ell_{kj}^{0}+T_j\leq\ell_k^{\mathrm{free}}$, that is $T_j\leq G_{kj}$. A toll above $U_j$ therefore collects no revenue on arc $j$, and lowering it to $U_j$ cannot reduce the revenue under the optimistic convention. These bounds thus keep at least one optimal solution of the NPP. We use them in all experiments.

\subsection{Breakpoint coordinate search}

The breakpoint coordinate search improves a toll vector by changing one toll at a time. It relies on the following property of the NPP. Fix every toll except $T_j$. For each commodity $k$, let $\alpha_{kj}$ be the cost of its cheapest path through arc $j$ when $T_j=0$, and let $\beta_{kj}$ be the cost of its cheapest path that avoids arc $j$. Commodity $k$ can use arc $j$ only while $\alpha_{kj}+T_j\leq\beta_{kj}$. The value $b_{kj}=\beta_{kj}-\alpha_{kj}$ is therefore the toll at which commodity $k$ stops using arc $j$, and we call each positive $b_{kj}$ a breakpoint of coordinate $j$.

Between two consecutive breakpoints, the set of commodities that use arc $j$ does not change. The revenue is then an affine function of $T_j$, and its slope equals the total demand routed through arc $j$, which is nonnegative. The revenue therefore increases until the next breakpoint. At a breakpoint, a commodity is indifferent between a path through $j$ and a path that avoids $j$, and the optimistic convention selects the path that gives the leader more revenue. The revenue at a breakpoint is therefore at least its limit from the left. Consequently, the best value of $T_j$, with all other tolls fixed, is zero or one of the breakpoints. Evaluating this finite set of candidates solves the one-dimensional problem exactly.

The search applies this property to the tolled arcs in turn. For each arc, it computes the breakpoints, evaluates every candidate value with the exact follower response, and keeps the best value if it improves the revenue. Here the exact follower response means that the shortest paths of all commodities are recomputed for the complete toll vector, with optimistic tie-breaking. One pass over all tolled arcs forms a round. The search stops when a round brings no improvement, when a maximum number of rounds is reached, or when the time budget expires. Section~\ref{sec:method} describes how the search processes a set of seeds.

\section{Literature review}\label{sec:related}

\begin{figure}[!htbp]
\centering
\includegraphics[width=\textwidth]{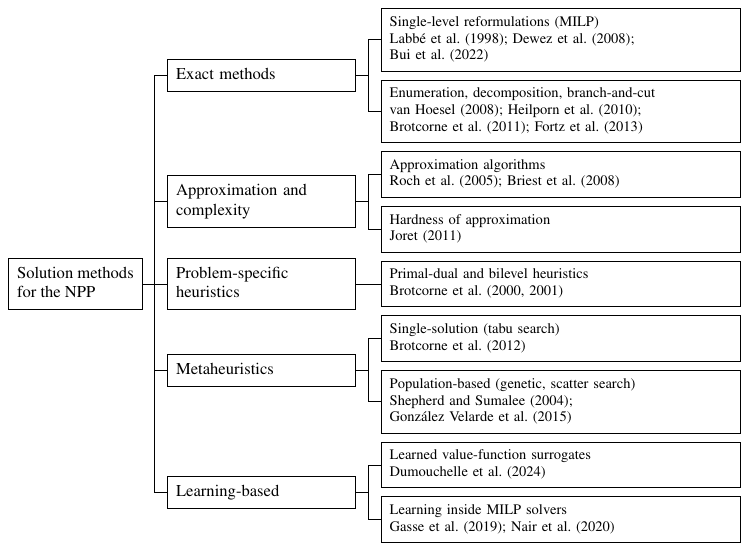}
\caption{Taxonomy of solution methods for the NPP.}
\label{fig:taxonomy}
\end{figure}

Figure~\ref{fig:taxonomy} organizes the methods that have been applied to the NPP into five families. The families are ordered by the guarantee they provide. Exact methods prove optimality, approximation algorithms bound the worst-case loss, heuristics and metaheuristics provide no guarantee, and learning-based methods rely on previously solved instances. The grouping builds on existing surveys of network pricing and bilevel optimization \citep{vanhoesel2008,labbeviolin2016,kleinert2021survey,bui2022catalog}.

\subsection{Exact methods}

\citet{labbe1998} introduce toll setting as a bilevel program and show that the general problem is NP-hard. Later work develops single-level formulations and strengthens them. \citet{dewez2008} propose new formulations and valid inequalities for a bilevel pricing problem. \citet{bui2022catalog} gather the formulations of the NPP in a catalog and compare them computationally. Other exact algorithms exploit the structure of the problem. \citet{brotcorne2011exact} generate candidate solutions partially, compute improved upper bounds recursively, and solve the network subproblems by column generation. For the variant with connected toll arcs, \citet{heilporn2010} study the polyhedral structure of the problem and \citet{fortz2013} propose a Dantzig--Wolfe reformulation. Exact methods prove optimality when they terminate. Their computation time, however, can become prohibitive on large instances or under short time limits.

\subsection{Approximation and complexity}

\citet{roch2005} prove that the NPP is strongly NP-hard. They also give a polynomial-time algorithm whose worst-case guarantee is $\frac{1}{2}\log_2 m_T+1$, where $m_T$ is the number of tolled arcs. \citet{briest2008} study a more general class of Stackelberg network pricing games. For a single follower, they show that setting the same price on all priceable arcs achieves a $(1+\varepsilon)\log m$ approximation for any $\varepsilon>0$, where $m$ is the number of priceable arcs. They extend this guarantee to $(1+\varepsilon)(\log k+\log m)$ for $k$ followers. \citet{joret2011} shows that the NPP is APX-hard. Unless P\,=\,NP, no polynomial-time algorithm can therefore guarantee solutions arbitrarily close to optimal on every instance. These guarantees grow with the size of the instance and do not provide near-optimal solutions in practice. Practical methods are therefore judged by the revenue they reach within a given time.

\subsection{Problem-specific heuristics}

\citet{brotcorne2000} study a freight tariff-setting problem in which the leader is one of several competing carriers and the follower is a shipper. They propose a class of heuristic procedures and validate them on small instances against optimal solutions of a mixed-integer formulation. They also report results on large instances that the exact method could not solve to optimality. \citet{brotcorne2001} extend this bilevel approach to toll optimization on a multicommodity transportation network, which is the setting of the present paper, and introduce the first MILP formulation of the NPP, based on strong duality \citep{bui2022catalog}. Such procedures give up the optimality certificate of exact methods in exchange for the ability to handle larger instances.

\subsection{Metaheuristics}

Metaheuristics explore the space of toll vectors without an optimality guarantee. \citet{brotcorne2012tabu} design a tabu search that exploits the features of the NPP and obtains near-optimal solutions on instances that are out of reach of exact combinatorial methods. \citet{shepherd2004} apply a genetic algorithm to choose toll levels and toll locations in road networks. \citet{gonzalez2015} apply scatter search at the upper level of a bilevel model that sets tolls on a capacitated multicommodity network. None of these methods uses information from previously solved instances.

\subsection{Learning-based methods}

Learning-based methods use previously solved instances to solve new ones faster. \citet{dumouchelle2024} consider a setting in which similar instances of a bilevel problem are solved routinely. Their framework, Neur2BiLO, trains a neural network to approximate the value function of the leader or of the follower and embeds this network in a mixed-integer program that is easier to solve. They evaluate it on four applications, namely knapsack interdiction, a critical node game, a donor--recipient healthcare problem, and discrete network design. Learning has also been used inside MILP solvers. \citet{gasse2019} train a graph convolutional neural network to imitate strong branching decisions in branch-and-bound. \citet{nair2020} combine a neural network that predicts partial assignments of the integer variables with a network that learns branching decisions. \citet{bengio2021} survey these uses of machine learning in combinatorial optimization.

Closest to our work, several methods predict solutions of MILPs and use them to find good primal solutions faster. \citet{ding2020} predict the values of binary variables with a graph convolutional network and use the prediction to speed up the solver's search for solutions. \citet{khalil2022} predict variable biases with a GNN and use them for node selection and warm starts. \citet{han2023} predict marginal probabilities of the variables and then search for feasible solutions in a neighborhood of the predicted solution. These methods address generic MILPs and predict binary variables. They do not address bilevel problems with continuous leader variables such as tolls.

To our knowledge, no published study learns toll vectors for the NPP or tests whether learned starting solutions improve heuristic search for this problem. We address this gap. We learn toll vectors from previously solved instances, refine them with breakpoint coordinate search, and measure the quality of the final solutions on instance classes seen and unseen during training.

\section{Our Approach}\label{sec:method}

\subsection{Pipeline}

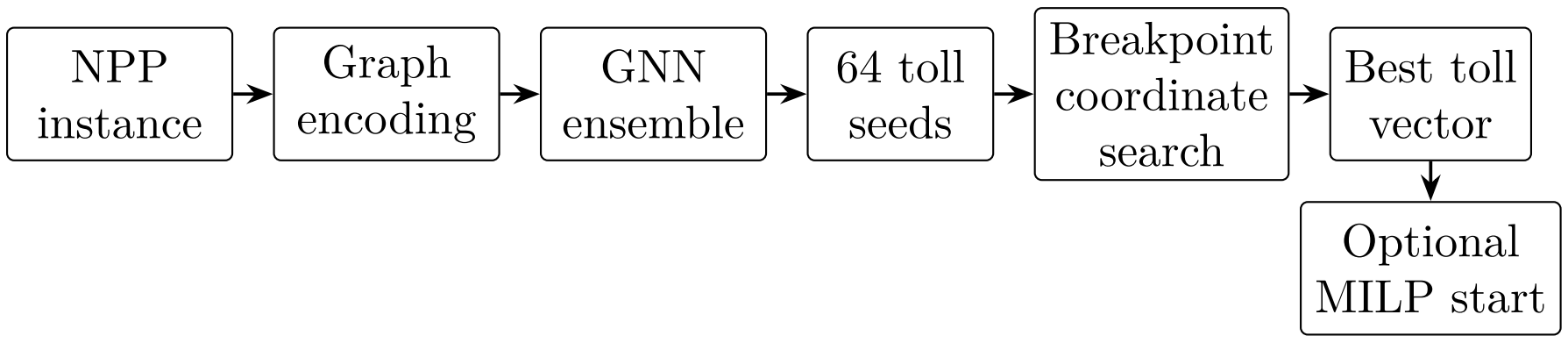
\begin{figure}[!htbp]
\centering
\begin{tikzpicture}[
  node distance=3mm and 3mm,
  box/.style={draw, rounded corners=1.5pt, align=center, minimum height=10mm, minimum width=17mm, inner sep=3pt, font=\footnotesize},
  smallbox/.style={draw, rounded corners=1.5pt, align=center, minimum height=10mm, minimum width=14mm, inner sep=3pt, font=\footnotesize},
  arr/.style={-{Stealth[length=2mm]}, line width=0.7pt}
]
\node[box] (inst) {NPP\\instance};
\node[box, right=of inst] (encode) {Graph\\encoding};
\node[box, right=of encode] (gnn) {GNN\\ensemble};
\node[smallbox, right=of gnn] (seeds) {64 toll\\seeds};
\node[box, right=of seeds] (search) {Breakpoint\\coordinate\\search};
\node[smallbox, right=of search] (best) {Best toll\\vector};
\node[smallbox, below=of best] (mip) {Optional\\MILP start};
\draw[arr] (inst) -- (encode);
\draw[arr] (encode) -- (gnn);
\draw[arr] (gnn) -- (seeds);
\draw[arr] (seeds) -- (search);
\draw[arr] (search) -- (best);
\draw[arr] (best) -- (mip);
\end{tikzpicture}
\caption{Learned-seed pipeline. The coordinate search refines the predicted toll vectors with the exact follower response, and the best vector can initialize the MILP solver.}
\label{fig:pipeline}
\end{figure}

Figure~\ref{fig:pipeline} shows our method. The input is a network pricing instance. A graph encoder builds features for tolled arcs, commodities, and their relations. Depending on the experiment, we use either a single GNN regressor (REG) or an ensemble of GNN regressors (REG-ENS) to predict normalized tolls. Both settings generate 64 candidate seeds. In the ensemble setting, we divide seed generation among the model members. Breakpoint coordinate search refines the seeds, using exact shortest-path responses to evaluate revenue. The best refined seed can also be supplied to the MILP solver as an initial incumbent.

\subsection{Graph encoding}

The encoder represents an instance with three feature groups. Each tolled arc is an arc node, each commodity is a commodity node, and a pair edge connects arc $j$ to commodity $k$ when that commodity can pay a positive toll on the arc. A second adjacency relation connects tolled arcs that share an endpoint. The representation does not depend on a fixed number of nodes or arcs.

We use seven features per tolled arc, four per commodity, and five per arc--commodity edge. Arc features include the useful toll bound relative to an instance scale, fixed cost, number and demand share of commodities that could use the arc, and shortest-path indicators. Commodity features include its maximum useful total toll, demand, number of relevant tolled arcs, and zero-toll distance. Pair features include bound ratios, demand, and detour measures. All continuous quantities are normalized by instance-level scales. The prediction target for a tolled arc is its toll divided by its useful upper bound.

\subsection{Regressor and training}

The regressor first maps each feature group to a 128-dimensional embedding. Four message-passing layers update arc, commodity, and pair-edge embeddings. Each layer passes information along arc-commodity relations in both directions, updates those relation embeddings, and shares messages between tolled arcs that have a common endpoint. Mean aggregation and residual updates allow inputs with different network sizes. A two-layer multilayer perceptron maps each final tolled-arc embedding to a scalar. A sigmoid bounds the normalized output.

The training objective is masked mean-squared error between predicted and labeled normalized tolls. Arcs that no commodity can use to pay a toll are excluded from the loss. We use AdamW with a cosine learning-rate schedule, batches of 32, an initial learning rate of $10^{-3}$, at most 300 epochs, and early stopping after 40 validation epochs without improvement. We clip gradients to norm 1. The benchmark classes and training and validation splits are described in Section~\ref{sec:protocol}.

The main ensemble combines three regressors trained independently with different random seeds, and the 64 seeds are divided across these three members. Section~\ref{sec:results} also compares the ensemble with five regressors trained separately. Within each model, the first prediction has no perturbation and the Gaussian noise scale increases linearly across its assigned seeds up to 0.3 in normalized toll units. This gives a deterministic central prediction and additional starts around it. Normalized outputs are clipped at 1.5 times the useful toll bound before search. A toll above this bound collects no revenue on its arc (Section~\ref{sec:problem}), and the coordinate search can replace it by a breakpoint. The label-source experiment trains the same architecture on either time-limited MILP labels or labels produced by 15 seconds of multistart search and 15 seconds of tabu search per training instance. We refer to these two variants as REG-ENS-MILP and REG-ENS-HEUR, respectively. We use REG-ENS-HEUR as the main model because its labels do not require an exact solver, and we report REG-ENS-MILP alongside it.

Table~\ref{tab:hyperparameters} in \ref{app:hyperparameters} lists all regressor and training settings.

\subsection{Seed refinement}

Algorithm~\ref{alg:breakpoint-search} gives the refinement procedure. The algorithm first evaluates each candidate seed with the exact follower and orders seeds by their raw revenue. It then refines the seeds one after another, in decreasing order of raw revenue, until the deadline. For each seed, the search changes one toll coordinate at a time, and the coordinate order is shuffled between rounds. A move is accepted when it increases the revenue of the current toll vector. The best toll vector found over all evaluations is recorded separately and returned at the deadline. The search stops at a local optimum, after 50 rounds, or when the shared wall-clock deadline is reached.

\begin{algorithm}[!htbp]
\caption{Breakpoint coordinate search for an ordered set of toll seeds}
\label{alg:breakpoint-search}
\begin{algorithmic}[1]
\Require Instance $I$, seeds $\mathcal{S}$, deadline $t_{\max}$, maximum rounds $R$
\Ensure Best toll vector $T^\star$ and revenue $r^\star$
\State Evaluate each $T\in\mathcal{S}$ with the exact follower, and record the best one as $T^\star$, $r^\star$
\State Sort $\mathcal{S}$ by decreasing raw revenue
\ForAll{$T_0\in\mathcal{S}$}
    \State $T\gets T_0$ and $r_T\gets R(I,T)$
    \For{$q=1$ to $R$}
        \State Set improved to false and shuffle the tolled-arc order
        \ForAll{tolled arcs $j$ in that order}
            \If{current time is at least $t_{\max}$}
                \State \Return $T^\star,r^\star$
            \EndIf
            \State Compute $B_j(T)$ from zero and the positive path-switching breakpoints
            \ForAll{$b\in B_j(T)$}
                \State Set $T'$ equal to $T$ with coordinate $j$ replaced by $b$
                \State Evaluate $r=R(I,T')$ with the exact follower
                \If{$r>r^\star$}
                    \State $T^\star\gets T'$ and $r^\star\gets r$
                \EndIf
                \If{$r>r_T$}
                    \State $T\gets T'$, $r_T\gets r$, and set improved to true
                \EndIf
                \If{current time is at least $t_{\max}$}
                    \State \Return $T^\star,r^\star$
                \EndIf
            \EndFor
        \EndFor
        \If{improved is false}
            \State \textbf{break}
        \EndIf
    \EndFor
\EndFor
\State \Return $T^\star,r^\star$
\end{algorithmic}
\end{algorithm}

For a coordinate update, we compute shortest-path distances from the distinct origins and to the distinct destinations, then evaluate each candidate breakpoint with the exact follower. Let $U_o$ and $U_d$ be the numbers of distinct origins and destinations. Breakpoint generation requires three batches of single-source shortest-path calculations, and there are at most $|K|+1$ exact revenue evaluations. Using binary-heap Dijkstra as the shortest-path routine, the work per coordinate is
\[
\begin{aligned}
O\big(& (2U_o+U_d)(|\mathcal{V}|+|A|)\log |\mathcal{V}|\\
&+(|K|+1)((U_o+U_d)(|\mathcal{V}|+|A|)\log |\mathcal{V}|+|K||A|\log |A|)\big).
\end{aligned}
\]
The actual runtime depends on repeated origins and destinations, sparsity, and the number of distinct breakpoints.

\subsection{Optional MILP initialization}

In the MILP warm-start experiment (\ref{app:mip-start}), the best toll vector found in a five-second warm phase is passed to HiGHS. We clip tolls to their useful bounds and derive the corresponding optimistic shortest paths. For HiGHS, we complete the start with path flows, shortest-path potentials, and toll payments so that the initial vector satisfies the MILP constraints. The warm phase and model construction count toward the experiment's wall-clock budget.

\section{Experimental protocol}\label{sec:protocol}

\subsection{Benchmarks and splits}

We evaluate all methods on 200 public instances from the benchmark catalog of \citet{bui2022catalog}. The instances are divided into four classes, G, V, H, and D, with 50 test instances in each class. Table~\ref{tab:benchmarks} reports their sizes.

The models are trained only on classes G and V. For each of these two classes, we generate 400 training instances and 50 validation instances, which are separate from the public test instances. The test instances of G and V therefore measure performance on the training distribution.

Classes H and D are never seen during training, and they test two kinds of generalization. Class H uses 12 by 12 grids, whereas class G uses 5 by 12 grids. H has the same number of nodes as V, but it has more arcs and more tolled arcs than any training class. H therefore tests larger instances with a grid structure. Class D uses Delaunay networks, a topology absent from the training classes. Its instances also have the most arcs and tolled arcs of the four classes, about twice as many as the instances of V. Class D therefore tests a larger size and an unseen topology at the same time.

\begin{table}[!htbp]
\centering
\small
\caption{Public test classes, with 50 instances each. Models are trained on G and V. Classes H and D are unseen and larger, and D also has an unseen topology.}
\label{tab:benchmarks}
\begin{tabular}{lrrrrP{3.4cm}}
\toprule
Class & Nodes & Arcs & Tolled arcs & Commodities & Role \\
\midrule
G & 60 & 206 & 42 & 30--50 & Training class \\
V & 144 & 402--418 & 80--84 & 30--50 & Training class \\
H & 144 & 528 & 106 & 30--50 & Larger, unseen grid size \\
D & 144 & 822--844 & 164--168 & 30--50 & Larger, unseen topology \\
\bottomrule
\end{tabular}
\end{table}

\subsection{Baselines}

Table~\ref{tab:baselines} summarizes the compared methods and their search components. All seed-based methods refine their seeds with the same breakpoint coordinate search, and all methods evaluate a toll vector with the same exact follower response. The comparison between seed-based methods therefore isolates the effect of the starting points. RAND and the learned methods generate 64 seeds per instance. Multistart runs the coordinate search from the zero toll vector and then from uniform random toll vectors until the deadline.

Following \citet{brotcorne2012tabu}, we implement a tabu search over breakpoint moves. It starts from the zero toll vector. Each iteration evaluates all breakpoint moves of eight randomly chosen non-tabu arcs and applies the best move, even if it lowers the revenue. The changed arc then stays tabu for $\max\{3,\lfloor |A^1|/4\rfloor\}$ iterations, and the search restarts from the best solution after 50 iterations without improvement.

\begin{table}[!htbp]
\centering
\small
\caption{Compared methods. Budgets of seed-based methods include feature computation and inference.}
\label{tab:baselines}
\begin{tabular}{P{2.4cm}P{3.3cm}P{4.3cm}P{1.7cm}}
\toprule
Method & Seed or initialization & Refinement & Budgets \\
\midrule
MILP & None & HiGHS cold start & 1, 10, 60 s \\
Tabu search & Zero toll vector & Simplified tabu search over breakpoint moves & 1, 10, 60 s \\
Multistart & Zero and uniform random tolls & Breakpoint coordinate search & 1, 10, 60 s \\
RAND & Uniform tolls in useful ranges & Breakpoint coordinate search & 1, 10, 60 s \\
REG-ENS-MILP & GNN ensemble trained on MILP labels & Breakpoint coordinate search & 1, 10, 60 s \\
REG-ENS-HEUR & GNN ensemble trained on heuristic labels & Breakpoint coordinate search & 10, 60 s \\
Nearest neighbors & Arc-level retrieval & Breakpoint coordinate search & 1, 10 s \\
MILP warm starts & Best warm-phase toll vector & HiGHS after a 5 s warm phase & 10, 60, 300 s \\
\bottomrule
\end{tabular}
\end{table}

\subsection{Metrics and statistical analysis}

For each instance, the revenue score of a method is 100 times the revenue it finds divided by the best-known reference revenue of that instance. The reference of an instance is the largest revenue found either by a 30-minute HiGHS run or by any method in our experiments. We limit the reference runs to 30 minutes because proving optimality can take several hours on some instances. As a result, the references are best-known values rather than proven optima. In addition, we did not compare them with the published optima for every instance.

In the main experiment, each stochastic method runs three times per instance, and we average the runs on each instance before averaging over the test instances. The comparison that includes REG-ENS-HEUR uses one run per method and instance. Paired comparisons use the same test instances for both methods and rely on Wilcoxon signed-rank tests with Holm correction where these tests were run. Figure~\ref{fig:multimodality} also shows 95\% confidence intervals. The MILP warm-start study also reports the primal integral over 300 seconds and the time needed to reach 99\% of the reference.

All equal-time scores include feature computation and model inference. Inference ran on a central processing unit (CPU), and generating the candidate seeds took approximately 2 to 13 seconds per test instance in the main experiment. Because this time counts toward the wall-clock budget, less time remains for the breakpoint search to refine the seeds. Short-budget scores therefore reflect both the quality of the seeds and the time required to generate them.

\subsection{Hardware and software}

We trained the models on an NVIDIA Tesla T4 graphics processing unit (GPU) provided by Google Colab. All evaluation runs, including model inference, were executed on a multi-core compute server, each run using one dedicated CPU core. The code is written in Python 3.11.3, and the MILP runs use the HiGHS solver through its Python interface \texttt{highspy}.

\section{Experiments and results}\label{sec:results}

Our experiments address five research questions.
\begin{list}{}{\setlength{\leftmargin}{3.6em}\setlength{\labelwidth}{3.2em}\setlength{\labelsep}{0.4em}}
\item[(RQ1)] Do learned seeds improve over classical starts under equal wall-clock budgets?
\item[(RQ2)] Does an ensemble of regressors generalize better than single regressors to larger instances and to an unseen topology?
\item[(RQ3)] How does inference time affect the learned seeds under short budgets?
\item[(RQ4)] Are heuristic labels sufficient to train the regressor?
\item[(RQ5)] Are high-revenue toll vectors concentrated in one region, and which learner produces the best raw seeds?
\end{list}
Each of the following subsections answers one research question.

\subsection{Performance under equal wall-clock budgets}

\begin{figure}[!htbp]
\centering
\includegraphics[width=\textwidth]{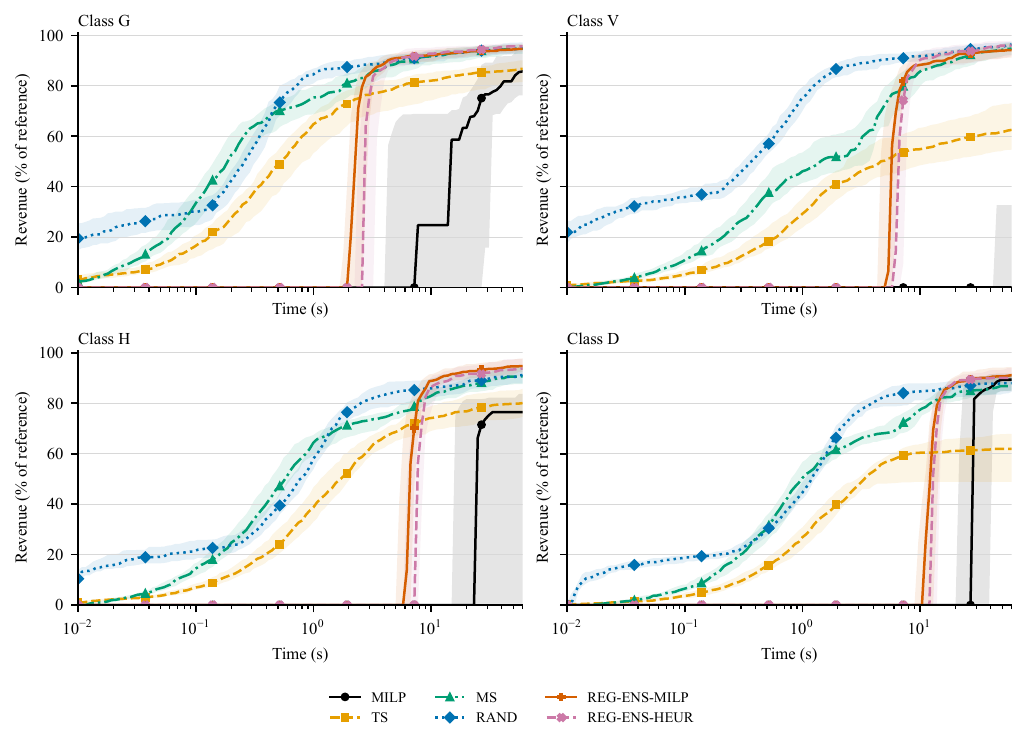}
\caption{Anytime revenue score by class, including inference time. Lines show the median over 50 instances and bands the interquartile range. MS is multistart and TS is tabu search.}
\label{fig:anytime}
\end{figure}

We first examine whether learned seeds improve over classical starts when all methods receive the same wall-clock budget (RQ1). Table~\ref{tab:main-results} reports the mean revenue score at 60 seconds, including inference time, and Figure~\ref{fig:anytime} shows the anytime trajectories by class.

\begin{table}[!htbp]
\centering
\caption{Mean revenue score at 60 seconds (\% of the best-known reference), with 50 instances per class. Bold marks the best mean. Asterisks mark significant paired differences between REG-ENS-HEUR and the strongest classical baseline after Holm correction (two pooled and eight class-level comparisons, on unrounded scores).}
\label{tab:main-results}
\begin{tabular}{lrrrrr}
\toprule
Method & G (\%) & V (\%) & H (\%) & D (\%) & All (\%) \\
\midrule
MILP & 78.5 & 16.8 & 55.9 & 88.3 & 59.9 \\
Tabu search & 85.0 & 63.0 & 79.6 & 59.2 & 71.7 \\
Multistart & 94.2 & 93.7 & 90.6 & 87.7 & 91.6 \\
RAND & 94.8 & \textbf{95.1} & 90.4 & 87.6 & 92.0 \\
REG-ENS-MILP & 94.4 & 93.7 & \textbf{94.5} & \textbf{91.9} & \textbf{93.6} \\
REG-ENS-HEUR & \textbf{94.8} & 94.0 & 93.8$^{*}$ & 91.3$^{*}$ & 93.5$^{*}$ \\
\bottomrule
\end{tabular}
\end{table}

Paired tests confirm the advantage of the learned seeds over all instances. REG-ENS-HEUR beats RAND on 128 of the 200 instances and multistart on 138, with Holm-adjusted $p$-values of $3.37\times 10^{-7}$ and $2.24\times 10^{-10}$. The gains come mainly from H and D, where it beats RAND on 39 and 45 of the 50 instances (adjusted $p<10^{-4}$). On G and V, its differences with RAND and multistart are not significant. The two learned variants have similar overall means, so we do not rank them.

Although there is no universal winner, learned seeds give the best overall revenue within 60 seconds, and their advantage is largest on the classes unseen during training.

\subsection{Ensembles and generalization}

\begin{figure}[!htbp]
\centering
\includegraphics[width=0.82\textwidth]{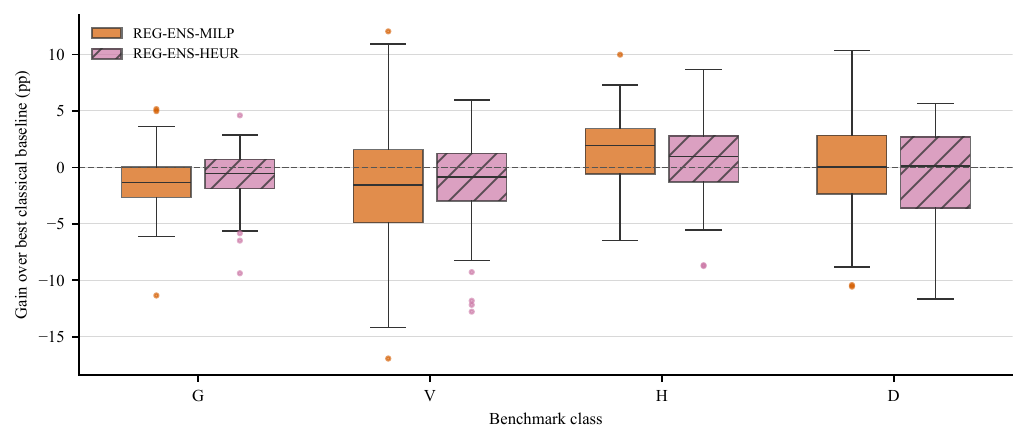}
\caption{Per-instance 60-second score difference between each learned variant and the best classical method on that instance. Boxes show the median and interquartile range over 50 instances, and whiskers extend to 1.5 times the interquartile range.}
\label{fig:generalization}
\end{figure}

We next ask whether the ensemble improves over single regressors on the larger and unseen classes H and D (RQ2). Figure~\ref{fig:generalization} shows, for each instance, the 60-second score difference between each learned variant and the best classical method on that instance, chosen after the runs.

The ensemble outperforms single regressors on H. At 10 seconds, REG-ENS-MILP reaches 75.8\% on H, against 61.0\% to 67.4\% for five regressors trained separately. Before refinement, the best of its 64 seeds reaches 44\% of the reference, against 24\% for the best of 64 random seeds. On D, the 10-second comparison is not informative, because inference takes about 13 seconds and exceeds the budget. At 60 seconds, both learned variants outperform RAND on H and D (Table~\ref{tab:main-results}).

Combining regressors therefore gives better starting points on the larger grid, and the 60-second results show that the gains carry over to the unseen topology.

\subsection{Short budgets and nearest-neighbor seeds}

This experiment measures how inference time affects the learned seeds under short budgets (RQ3). Table~\ref{tab:short-budgets} compares REG-ENS-MILP with RAND at 1, 10, and 60 seconds, including the time needed to generate the seeds.

The learned seeds lose at short budgets because generating them takes about 2 to 13 seconds per instance. No learned seed is available within 1 second, and at 10 seconds little time remains for refinement. A faster learner reduces this cost. The k-nearest-neighbor (KNN) method retrieves seeds from similar arcs of the training instances in less than a second. In the same experiment, KNN reaches 64.0\% overall at 1 second, against 65.1\% for RAND, and 88.8\% at 10 seconds, against 88.1\%. At 10 seconds, its advantage is largest on H, with 90.3\% against 85.3\%, and on D, with 88.6\% against 84.3\%.

The value of learned seeds therefore depends on the cost of producing them. The regressor pays off only when the budget absorbs its inference time, whereas retrieved seeds already help at 10 seconds.

\begin{table}[!htbp]
\centering
\small
\caption{Mean revenue score (\% of the best-known reference) at equal budgets, including seed generation. A score of 0.0 means that no learned seed was ready within the budget. These RAND values come from the main experiment and differ slightly from Table~\ref{tab:main-results}.}
\label{tab:short-budgets}
\begin{tabular}{lrrr}
\toprule
Budget (s) & RAND (\%) & REG-ENS-MILP (\%) & Difference (pp) \\
\midrule
1 & \textbf{65.6} & 0.0 & $-65.6$ \\
10 & \textbf{88.2} & 70.0 & $-18.2$ \\
60 & 92.1 & \textbf{93.6} & $+1.6$ \\
\bottomrule
\end{tabular}
\end{table}

\subsection{Heuristic labels and time-limited MILP labels}

We then test whether heuristic labels suffice to train the regressor, or whether solver-generated labels are needed (RQ4).

Table~\ref{tab:labels} reports the 10-second scores of models trained on each label source, with 100 or 400 training instances per class.

The time-limited MILP labels are of low quality. Only 1.1\% of the 900 MILP label runs were proved optimal, and the median optimality gap of these labels was 27\% on G and 70\% on V. On 66\% of the V instances, the MILP label had lower revenue than the heuristic label. The heuristic-label model outperforms the MILP-label model, and the paired difference is significant after Holm correction ($p=0.0238$). With heuristic labels, 100 training instances per class already match the score obtained with 400.

Cheap heuristic labels are therefore sufficient on these benchmarks, and time-limited MILP labels do not improve the seeds.

\begin{table}[!htbp]
\centering
\small
\caption{REG-ENS scores at 10 seconds (\% of the best-known reference, inference included) by label source and training-set size. Bold marks the best score in each column.}
\label{tab:labels}
\setlength{\tabcolsep}{4pt}
\begin{tabular}{P{3.4cm}rrrrr}
\toprule
Training labels & G (\%) & V (\%) & H (\%) & D (\%) & All (\%) \\
\midrule
MILP, 100 per class & 91.1 & 86.4 & 68.4 & 3.8 & 62.4 \\
MILP, 400 per class & 92.0 & 87.7 & 77.2 & 10.2 & 66.8 \\
Heuristic, 100 per class & 91.6 & \textbf{90.0} & 76.4 & \textbf{16.3} & 68.6 \\
Heuristic, 400 per class & \textbf{92.2} & 89.1 & \textbf{78.3} & 15.0 & \textbf{68.7} \\
\bottomrule
\end{tabular}
\end{table}

\subsection{Near-optimal modes and learner comparison}

\begin{figure}[!htbp]
\centering
\includegraphics[width=\textwidth]{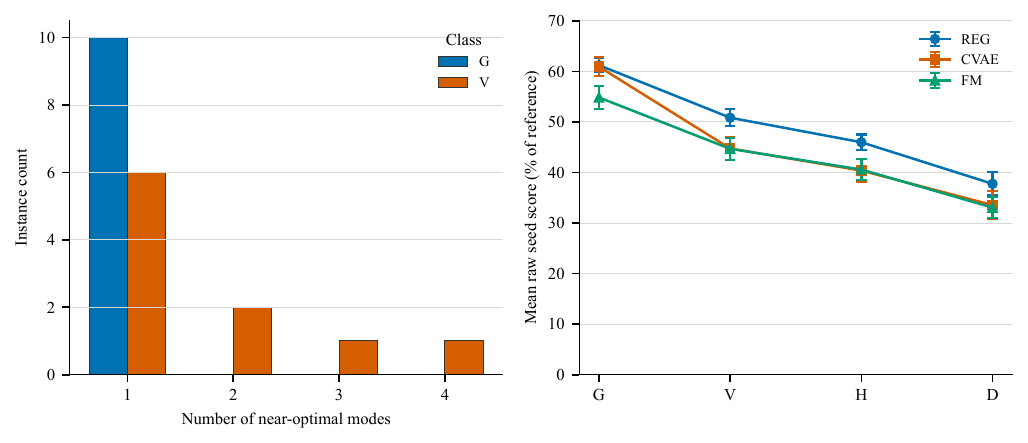}
\caption{Left, number of near-optimal modes for 10 G and 10 V instances (solutions within 1\% of the best value, RMS distance below 0.15). Right, mean best-of-64 raw seed scores of REG, CVAE, and FM over 50 instances per class, with 95\% confidence intervals.}
\label{fig:multimodality}
\end{figure}

Finally, we study whether high-revenue toll vectors are concentrated in one region, and which learner produces the best raw seeds (RQ5). For 20 instances, 10 from G and 10 from V, we ran up to 400 starts per instance with a 120-second search and kept the solutions within 1\% of the best value found. Two such solutions belong to the same mode when their root-mean-square (RMS) distance in normalized toll space is below 0.15. Figure~\ref{fig:multimodality} shows the number of modes (left) and the raw seed scores of three learners (right).

On the four instances with several modes, averaging the near-optimal toll vectors gives only 78.7\% of the reference, and the midpoints between modes give 84.4\%. A regressor that averages across modes would therefore lose revenue on these instances. On the same instances, raw REG predictions have a median score of 41.8\%, so most of the final quality comes from the refinement.

REG is a point regressor, whereas the conditional variational autoencoder (CVAE) and the flow-matching model (FM) are generative models that share its graph backbone. REG is also the fastest of the three, with median sampling times of 2 to 13 seconds per instance, against 5 to 26 seconds for CVAE and 22 to 107 seconds for FM. KNN, which is not shown in the figure, gives the best raw seeds on D, with 44\% against 38\% for REG.

High-revenue toll vectors are therefore usually concentrated in one region. A point regressor is sufficient in this setting, and the generative models add sampling time without producing better seeds.

\section{Discussion}\label{sec:discussion}

The experiments indicate that seed quality and search time are complementary. At 60 seconds, the heuristic-label regressor supplies toll patterns that yield higher revenue than random starts on H and D, and exact-follower coordinate search converts those starts into feasible toll solutions. Its gains over multistart are 3.2 percentage points on H and 3.6 points on D. The near-optimality analysis also shows why prediction alone is not enough. Even on the multimodal instances, a raw regressor prediction has a low median score before refinement.

Inference time is part of the method's cost. On CPU, the ensemble can use most of a one- or ten-second budget before refinement begins. Under measured equal-time budgets, RAND performs better than REG-ENS-MILP at 1 and 10 seconds. At 60 seconds, REG-ENS-HEUR exceeds RAND by 1.5 percentage points overall, although it remains 1.1 points below RAND on V. Faster inference or precomputed seeds may change this balance, but that possibility has not been tested here.

The label-source comparison shows that heuristic labels can train a model that outperforms the time-limited MILP-label model at 10 seconds. The heuristic-label model also improves on RAND and multistart under the 60-second budget. These results suggest that heuristic labels can provide sufficient training signal for useful seed generation in the tested setting.

The empirical evidence has several limits. First, the study covers one bilevel pricing problem and synthetic benchmark classes rather than operational network data. All classes also have 30 to 50 commodities, so we did not test generalization in the number of commodities. Second, the learned method needs labeled training instances from related classes. Labelling the 800 training instances with heuristics took about 6.7 hours of computation, and the training time is not included in the reported budgets. Third, learned seeds and coordinate search provide no optimality guarantee, and the reference values are best-known values rather than published optima.

Finally, the evidence would be strengthened by more experiments. These include longer runs, a more sophisticated exact solver such as Gurobi, comparisons with published optima, faster batched inference, repeated training runs, and further ablations and baselines.

\section{Conclusion}\label{sec:conclusion}

We studied learned warm starts for the NPP by combining a GNN ensemble regressor trained on heuristic labels with breakpoint coordinate search and exact follower evaluation. Under a 60-second wall-clock budget that includes inference, this method reached 93.5\% of the best-known reference across 200 public instances, 1.5 percentage points above random seeds with the same refinement. Its gains over multistart were 3.2 points on H and 3.6 points on the unseen Delaunay class D. In a separate 10-second comparison, the heuristic-label model trained on 400 instances per class scored 68.7\% overall, compared with 66.8\% for the MILP-label model.

The findings are limited to one bilevel pricing problem and synthetic benchmark classes. The learner requires training instances from related network classes, and its seeds carry no optimality guarantee. The reference values are best known rather than proven optima, and inference latency limits the method under short budgets. Longer runs and a more sophisticated exact solver such as Gurobi would strengthen the comparison.

Future work should first reduce inference time to clarify the learned method's value under short budgets. It should then test self-improving training, in which the learner proposes tolls for new instances, breakpoint search refines them under exact follower evaluation, and the resulting high-quality toll vectors are added to the training data for another training cycle. Further studies should consider additional bilevel pricing and interdiction problems, real network data, and tighter integration with exact solvers.

\appendix
\section{Regressor and training settings}\label{app:hyperparameters}

Table~\ref{tab:hyperparameters} lists the architecture and training settings of the regressor described in Section~\ref{sec:method}.

\begin{table}[!htbp]
\centering
\small
\caption{Regressor architecture and training settings used in the experiments.}
\label{tab:hyperparameters}
\begin{tabular}{P{4cm}P{7.8cm}}
\toprule
Setting & Value \\
\midrule
Arc, commodity, pair-edge input dimensions & 7, 4, 5 \\
Hidden dimension & 128 \\
Message-passing layers & 4 \\
Readout & Two-layer multilayer perceptron with sigmoid output \\
Loss & Masked mean-squared error on normalized tolls \\
Optimizer & AdamW with cosine learning-rate schedule \\
Initial learning rate & $10^{-3}$ \\
Batch size & 32 \\
Maximum epochs and early-stopping patience & 300 and 40 \\
Gradient clipping norm & 1 \\
Weight decay & 0 \\
Training and validation data & See Section~\ref{sec:protocol} \\
Regressor members in the main evaluation ensemble & 3 \\
Candidate toll vectors per instance & 64 \\
Maximum normalized Gaussian noise scale & 0.3 \\
\bottomrule
\end{tabular}
\end{table}

\section{Learned starts for the MILP solver}\label{app:mip-start}

\begin{figure}[!htbp]
\centering
\includegraphics[width=\textwidth]{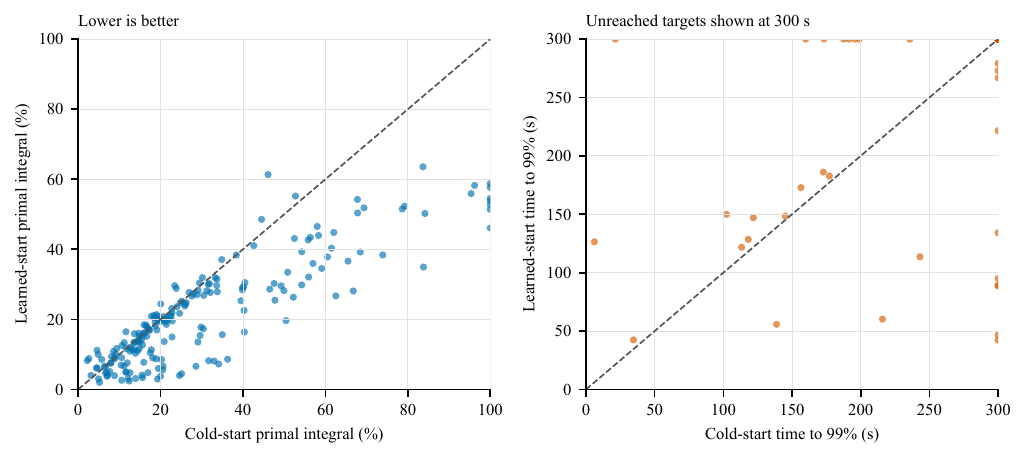}
\caption{Per-instance comparison of cold-start HiGHS and HiGHS started from REG-ENS-MILP seeds, with a 300-second budget. Left, primal integral (lower is better). Right, time to reach 99\% of the reference, with unreached targets shown at 300 seconds. The diagonal marks equal performance.}
\label{fig:mip-start}
\end{figure}

This appendix evaluates whether learned seeds improve the anytime performance of the MILP solver. Figure~\ref{fig:mip-start} compares cold-start HiGHS with HiGHS initialized by the best REG-ENS-MILP toll vector found during a five-second warm phase. At 300 seconds, the learned start improves the mean primal integral and final score relative to a cold start. Random-seed warm starts perform better than both learned and cold starts on these measures. The benefit is concentrated on G. On V, H, and D, inference often exceeds the five-second warm-phase allocation and leaves less time for HiGHS. The learned start helps relative to a cold start but does not outperform random initialization under this timing setup. We did not run a paired significance test for this comparison.

\section*{CRediT authorship contribution statement}
\textbf{Nazim Abdeerhmane Aouni:} Conceptualization, Methodology, Software, Validation, Formal analysis, Investigation, Data curation, Visualization, Writing -- original draft, Writing -- review \& editing.

\section*{Declaration of competing interest}
The author declares that he has no known competing financial interests or personal relationships that could have appeared to influence the work reported in this paper.

\section*{Funding}
This research did not receive any specific grant from funding agencies in the public, commercial, or not-for-profit sectors.

\section*{Code and data availability}
The code, trained models, training labels and experiment records are available in the following repository:\\
\url{https://github.com/nazim-aouni/network-pricing-warmstart}.\\
A single script reproduces the reports and figures of the paper, and can also rerun the training and the experiments.

\section*{Declaration of generative AI and AI-assisted technologies in the manuscript preparation process}
OpenAI Astra 6.3 and Anthropic's Claude Opus 5.5 were used to write code, particularly plotting scripts, and to refine the writing of multiple sections. The author is responsible for the scientific content and claims in this paper.

\bibliographystyle{elsarticle-harv}
\bibliography{references}

\end{document}